\documentclass[sigconf, nonacm]{acmart}
\usepackage{flafter}

\setcopyright{none}

\begin{document}

\title{DTC: Post-Hoc Optimization of Transition Consistency in Knowledge Tracing Models}



\author{Zilyu Ji}
\orcid{0009-0008-1431-8518}
\affiliation{%
  \institution{University of Wisconsin--Madison}
  \city{Madison}
  \state{Wisconsin}
  \country{USA}
}
\email{zji57@wisc.edu}

\author{Jionghao Lin}
\orcid{0000-0003-3320-3907}
\correspondingauthor

\affiliation{%
  \institution{The University of Hong Kong}
  \city{Hong Kong}
  \country{China}
}



\email{jionghao@hku.hk}

\begin{abstract}

Knowledge tracing (KT) models are used to estimate students' evolving knowledge states and inform personalised instructional decisions. Although deep KT models achieve strong predictive performance, desirable behavioral properties of their predictions are not necessarily guaranteed, and existing approaches typically address such properties through architectural changes or training-time objectives. We focus on a complementary question: whether an already-trained KT model can be adapted post hoc to improve a specified behavioral property while preserving the behavior of the original predictor. Specifically, we study transition consistency, which captures whether changes in predicted mastery across consecutive opportunities on the same knowledge component are consistent with students' observed responses. We introduce Differentiable Transition Consistency (DTC), a differentiable surrogate for transition consistency, and establish its relationship with the discrete Transition Consistency Rate (TCR). We then formulate post-hoc behavioral adaptation as optimizing DTC while anchoring the adapted model to the frozen base predictor through prediction-space KL divergence. Across eight KT architectures and three datasets, optimizing DTC consistently improves transition consistency with negligible changes in AUC. Prediction-space KL anchoring provides a favorable balance between behavioral improvement and preservation of the original model, producing substantially smaller changes in predictive behavior than unconstrained or alternative adaptation strategies. Importantly, the adaptation also largely preserves the soft equal-opportunity behavior of the base model, suggesting that improving one behavioral property need not substantially disrupt an orthogonal validated property. These findings support post-hoc adaptation as a practical approach to improving behavioral properties of trained KT models. The code is available at https://github.com/GEMLab-HKU/DTC-repo

\end{abstract}



\maketitle

\section{Introduction}
The long-standing educational principle of \textit{yin cai shi jiao}, adapting instruction to the needs of individual learners, is difficult to realize at the scale of modern online education \cite{abdelrahman2023knowledge}. Intelligent Tutoring Systems (ITS) address this challenge by computationally modeling learners' evolving states to provide individualized instruction, with many studies demonstrating benefits to student learning \cite{ma2014intelligent,kulik2016effectiveness}. Knowledge tracing (KT) is a central learner-modeling component of such systems, estimating students' evolving knowledge states or mastery signals from their learning interactions \cite{abdelrahman2023knowledge}. These estimates enable online educational systems to adapt instruction through applications such as personalized exercise recommendation \cite{ai2019concept}, learning-path planning \cite{cai2019learning}, and targeted intervention \cite{wan2023pedagogical}.

A KT model's predictions can determine which learning opportunities a student receives. Consequently, its behavioral properties can have downstream educational consequences \cite{koedinger2013using,yannier2024ai}, requiring KT models to be not only accurate but also behaviorally sensible. Yet modern deep KT models are trained and selected predominantly for next-response prediction, so desirable behavioral properties are generally neither guaranteed nor directly optimized. Existing approaches typically introduce such behavior through model architecture or training-time objectives, leaving the post-hoc improvement of an already-trained KT model comparatively unexplored.

Behavioral requirements may also arise after a model has already been trained and deployed. In production machine-learning systems, modifying a model can require renewed training, evaluation, and deployment, while model changes may interact with data and surrounding system components \cite{2969442.2969519}. This motivates a complementary setting: Can a specified behavioral property be improved \emph{post hoc} while preserving the predictive behavior of the existing model without retraining it from scratch?

Recent transition-consistency metrics make this question measurable. Transition Consistency Rate (TCR) evaluates if changes in predicted mastery between consecutive practices of the same knowledge component agree with the direction implied by the observed response \cite{bai2026beyond}. However, TCR itself is discrete and non-differentiable, and optimizing it post hoc introduces a second problem: how to improve the target behavior without changing an already-trained predictor. We therefore study three research questions:
\begin{itemize}
    \item \textbf{RQ1:} Can transition consistency be directly optimized?  \\Specifically, does optimizing a differentiable surrogate, DTC, reliably improve TCR across KT architectures?

    \item \textbf{RQ2:} How should the original model be preserved during post-hoc optimization? In particular, is prediction-space KL anchoring an effective preservation mechanism relative to joint training and alternative post-hoc adaptation methods?

    \item \textbf{RQ3:} Does post-hoc transition-consistency optimization preserve other validated properties of the base model, beyond predictive performance? We study this through preservation of soft equal opportunity behavior.
\end{itemize}
To answer these questions, we introduce \textbf{D}ifferentiable \textbf{T}ransition \textbf{C}onsistency (\textbf{DTC}), a differentiable surrogate for transition consistency, and establish both a surrogate bound on TCR and convergence to the discrete transition-consistency metrics. To our knowledge, this is the first work in KT to study post-hoc behavioral adaptation while explicitly anchoring the adapted model’s predictions to those of the original model. We formulate this setting as property optimization under a KL anchor to the frozen base predictor and compare it with representative function-space, weight-space, and restricted-adaptation alternatives across diverse KT architectures and datasets. Finally, we examine whether the adapted models preserve both predictive performance and an orthogonal fairness property of the original model.

\section{related work}
\subsection{Knowledge Tracing and Interpretability}
Early KT models explicitly encoded educational assumptions into their model structure. Bayesian Knowledge Tracing (BKT) represents mastery as a latent binary state and updates the posterior probability of mastery after each observed student response \cite{corbett1994knowledge}. Its estimated knowledge state therefore evolves according to an explicit probabilistic model of how student evidence should affect mastery. AFM, in contrast, models response correctness with logistic regression in which the number of prior practice opportunities on a knowledge component is an explicit covariate; the corresponding coefficient captures the estimated contribution of additional practice \cite{cen2006learning}. Thus, the effect of practice is directly parameterized.

Deep KT models relaxed these hand-specified rules in favor of more expressive sequence representations. DKT pioneered this shift by using a recurrent neural network (RNN) to model student interaction sequences and demonstrated strong predictive performance on large-scale datasets \cite{piech2015deepknowledgetracing}. Subsequent work observed that DKT's predictions could fluctuate inconsistently across timesteps and introduced auxiliary regularization to encourage smoother, more stable transitions \cite{yeung2018addressingproblemsdeepknowledge}. In this transition from classical to deep KT, behavioral structure moved from being encoded directly in the model form to being encouraged through soft objectives.

As deep KT continued to diversify, architectural inductive biases and specialized objectives became the main way to incorporate assumptions about student learning. Among attention-based models, AKT combines monotonic attention with Rasch-inspired question representations \cite{ghosh2020contextawareattentiveknowledgetracing}, while DenoiseKT targets attention noise caused by cognitively irrelevant historical interactions \cite{ijcai2025p1069}, and UKT uses stochastic representations and Wasserstein self-attention to model uncertainty in knowledge-state transitions \cite{cheng2025uncertaintyawareknowledgetracing}. Beyond attention, PSI-KT explicitly models learner traits and prerequisite structure through a hierarchical generative model, while GRKT uses graph neural networks and a three-stage learning process to model interactions among knowledge concepts \cite{zhou2024predictivescalableinterpretableknowledge,cui2024leveragingpedagogicaltheoriesunderstand}. CMKT instead introduces a counterfactual training constraint so that factual and response-flipped mastery estimates follow a prescribed ordering \cite{Zhang_2023}. Together, these works show that modern KT increasingly expresses educational structure through learned representations, architectural biases, and soft optimization objectives rather than through a single hand-specified model form.

However, because these mechanisms are introduced through model design or training, incorporating a new behavioral requirement generally entails modifying and retraining the model itself. This motivates a complementary question: whether desired behavior can be imposed after the predictive model has been trained.

\subsection{Post-hoc Model Adaptation in Algorithmic Fairness}
Separating predictive training from subsequent behavioral modification, while unexplored among the KT community, has been a well-established practice in algorithmic fairness and large language model (LLM) post-training.

Algorithmic fairness provides a clear precedent for post-hoc adjustment of potentially unfair predictors. Methods employed here usually exploit the convexity in their analysis. Early post-processing methods such as EqOdds transform the predictions of a frozen base model to satisfy equalized odds or equal opportunity without refitting the underlying predictor  \cite{hardt2016equalityopportunitysupervisedlearning}. Building on this setting, CalEqOdds shows that, when groups have different proportions of positive outcomes, calibration is generally incompatible with equalized odds except under perfect prediction, and proposes a calibrated relaxation \cite{pleiss2017fairnesscalibration}. More recent methods formulate post-hoc fairness as an explicit optimization problem: FairProjection projects the predictions of a frozen base model onto one satisfying group-fairness constraints \cite{alghamdi2022adultcompasfairnessmulticlass}, while FRAPPE goes one step further by training a fairness-correction layer on top of the frozen predictor, optimizing the fairness objective while preserving the predictive behavior of the original model \cite{tifrea2024frappegroupfairnessframework}.

\subsection{Post-hoc Model Adaptation in the LLM era}
Classical fairness post-processing establishes that a desired behavioral property can be imposed after a predictor has been trained, but often relies on convex structure specific to the fairness constraint. In the LLM era, this principle has been extended to deep models, where post-hoc adaptation is more generally formulated as optimizing a new property while restricting deviation from a pretrained reference model. The restriction may act in weight space, function space, or through a restricted intervention parameterization.

\subsubsection{Weight-Space}
Weight space methods generally restrict the parameters' deviation from the base model directly. $L^2-SP$ penalizes the squared error from the base model like an L2 regularization term, and EWC attaches a diagonal Fisher matrix term before the squared error penalty \cite{li2018explicitinductivebiastransfer,Kirkpatrick_2017}. Instead of adding the restriction into the objective, WiSE-FT designs a mixing coefficient to linearly interpolate between the base model and the model after finetuning \cite{wortsman2022robustfinetuningzeroshotmodels}. However, weight-space measure is not always representative of how model behavioral changes, calling for a need for a more direct specification. \cite{benjamin2019measuringregularizingnetworksfunction}

\subsubsection{Function-Space}
Function-space methods control adaptation by directly limiting changes in the model’s predictions or predictive distribution. LwF provides an early example by jointly optimizing a new-task objective with a distillation loss that preserves the outputs of the original model \cite{li2017learningforgetting}. In reinforcement learning, TRPO formalizes a related principle by constraining policy updates within a KL-defined trust region \cite{schulman2017trustregionpolicyoptimization}. This general idea of optimizing new behavior while controlling deviation from a reference policy subsequently became central to LLM alignment and reasoning through PPO-based RLHF \cite{ouyang2022traininglanguagemodelsfollow}, DPO \cite{rafailov2024directpreferenceoptimizationlanguage}, and GRPO \cite{shao2024deepseekmathpushinglimitsmathematical}.

\subsubsection{Parameter-Efficient Finetuning (PEFT)}
PEFT adapts a model to a target distribution while leaving most parameters unchanged, reducing computational requirements. Recent evidence suggests that sometimes when the restriction is aggressive, like with a low rank for LoRA, the original model's property is better preserved under PEFT than under traditional full finetuning \cite{biderman2024loralearnsforgets}.

The difference between KT community and other communities that uses post-hoc adaptation as a mature method mainly lies in evaluation. The Fairness community has long-established equalized odds or equal opportunity, while the LLM community treats it as a standard task for reasoning. Recent transition-consistency metrics provide a measurable target for post-hoc adaptation in KT.

\section{Problem formulation} 

Knowledge-Tracing is a sequential modeling task from $t = 1,\dots,T$, and at each timestep $t$, the model sees the question $q_t$ and the knowledge-component that the question belong $k_t$, and is tasked to predict the student's response $r_t$ from the history. Therefore, the shape of one practice record of a student has the shape $D= \{(q_1,k_1,r_1),\dots,(q_T,k_T,r_T)\}$. We define one such triplet as $d_t$ at $t $

\subsection{Transition-consistency metric}
Conventionally, KT models are evaluated by their accuracy in predicting the next response $r_t$. Transition-consistency metrics instead examine consecutive interactions with the same knowledge component (KC). Define a same-KC practice pair as
\[
(t,t'):
t<t',
k_t=k_{t'},
t'-t\le max\_gap,
\nexists\, t^*\in(t,t')\ \text{s.t.}\ k_{t^*}=k_t .
\]
Thus, $t'$ is the student's next opportunity, within the same student interaction sequence, to practice the KC encountered at $t$, subject to the maximum-gap restriction. Let $(\hat p_t,\hat p_{t'})$ denote the model’s estimated KC mastery scores at these two opportunities, where both predictions are obtained from the same sequence. Transition consistency requires the predicted mastery of the KC to increase following a correct response and decrease following an incorrect response \cite{bai2026beyond}. Note that the two requirements can be written compactly as:\[
(2r_t-1)(\hat p_{t'}-\hat p_t)\ge 0.
\]

The soft transition-consistency requirement allows equality, whe\-reas its hard counterpart requires 
\[
(2r_t-1)(\hat p_{t'}-\hat p_t)> 0.
\]

Accordingly, Soft Transition Consistency Rate (STCR) and Hard Transition Consistency Rate (HTCR) measure the proportion of same-KC practice pairs satisfying the corresponding requirement:
\[
\mathrm{STCR}
=
\frac{1}{|\mathcal P|}
\sum_{(t,t')\in\mathcal P}
\mathbb{I}\!\left[
(2r_t-1)(\hat p_{t'}-\hat p_t)\ge 0
\right],
\]
and
\[
\mathrm{HTCR}
=
\frac{1}{|\mathcal P|}
\sum_{(t,t')\in\mathcal P}
\mathbb{I}\!\left[
(2r_t-1)(\hat p_{t'}-\hat p_t)>0
\right],
\]
where $\mathcal P$ denotes the set of valid same-KC practice pairs across all student sequences defined above.

\subsection{DTC}

The indicator functions in STCR and HTCR are non-differentiable and therefore
cannot be directly optimized with gradient-based methods. We introduce a smooth
surrogate by defining, for each same-KC practice pair $(t,t')\in\mathcal P$,
\[
x_{t,t'}
=
(2r_t-1)
\left[
\ell(\hat p_{t'})-\ell(\hat p_t)
\right],
\qquad
\ell(p)=\log\frac{p}{1-p}.
\]
As the logit function is strictly increasing, the transition-consistency
condition is equivalently
\[
x_{t,t'} \ge 0.
\]

\noindent We replace the discrete indicator with the logistic function
\[
c_\tau(x)
=
\sigma\!\left(\frac{x}{\tau}\right)
=
\frac{1}{1+\exp(-x/\tau)},
\qquad \tau>0,
\]
where $\tau$ is a parameter of choice, and define
\[
\mathrm{DTC}_\tau
=
\frac{1}{|\mathcal P|}
\sum_{(t,t')\in\mathcal P}
c_\tau\!\left(x_{t,t'}\right).
\]
The score is centered at $1/2$: a directionally consistent transition receives
credit greater than $1/2$, an inconsistent transition receives credit less than
$1/2$, and an unchanged prediction receives  $1/2$.

\subsection{properties of DTC}
In this section, we aim to show that DTC is a nice surrogate for TCR optimization. We show that as DTC approaches 1, so does STCR:

\begin{theorem}\label{thm:sandwich}
For any $\tau>0$,
\[
2\,\mathrm{DTC}_\tau-1
\;\le\;
\mathrm{STCR}
\;\le\;
2\,\mathrm{DTC}_\tau.
\]
Consequently, any sequence of predictors satisfying
$\mathrm{DTC}_\tau\to1$ also satisfies
$\mathrm{STCR}\to1$.
\end{theorem}

For a uniformly sampled same-KC practice pair, let
\[
x=x_{t,t'}.
\]
By definition,
\[
\mathrm{DTC}_\tau=\mathbb E[c_\tau(x)],
\qquad
\mathrm{STCR}=\Pr(x\ge0).
\]

Since $c_\tau(x)<1/2$ for $x<0$ and $c_\tau(x)\le1$,
\[
\mathrm{DTC}_\tau
\le
\mathrm{STCR}
+\frac12(1-\mathrm{STCR})
=
\frac{1+\mathrm{STCR}}{2},
\]
which implies
\[
\mathrm{STCR}\ge2\,\mathrm{DTC}_\tau-1.
\]

Conversely, since $c_\tau(x)\ge1/2$ for $x\ge0$ and
$c_\tau(x)\ge0$,
\[
\mathrm{DTC}_\tau\ge\frac12\mathrm{STCR},
\]
which implies
\[
\mathrm{STCR}\le2\,\mathrm{DTC}_\tau.
\]
This gives the stated sandwich.

Finally, if $\mathrm{DTC}_\tau\to1$, then
\[
1\ge\mathrm{STCR}
\ge2\,\mathrm{DTC}_\tau-1\to1,
\]
so $\mathrm{STCR}\to1$.

We then show that STCR/HTCR are DTC's limiting condition:
\begin{theorem}\label{thm:DTC-limit}
For any fixed set of same-KC practice pairs,
\[
\lim_{\tau\to0^+}\mathrm{DTC}_\tau
=
\frac{1}{2}
\left(
\mathrm{HTCR}+\mathrm{STCR}
\right).
\]
In particular, if no pair has an exactly tied prediction,
\[
\hat p_{t'}\neq \hat p_t
\qquad
\forall (t,t')\in\mathcal P,
\]
then
\[
\lim_{\tau\to0^+}\mathrm{DTC}_\tau
=
\mathrm{HTCR}
=
\mathrm{STCR}.
\]
\end{theorem}

Recall that
\[
c_\tau(x)
=
\sigma\!\left(\frac{x}{\tau}\right).
\]
For any fixed $x\in\mathbb R$,
\[
\lim_{\tau\to0^+} c_\tau(x)
=
\begin{cases}
1, & x>0,\\[2mm]
\frac12, & x=0,\\[2mm]
0, & x<0.
\end{cases}
\]
Equivalently,
\[
\lim_{\tau\to0^+} c_\tau(x)
=
\mathbb{I}[x>0]
+
\frac12\mathbb{I}[x=0].
\]
Since $\mathcal P$ is finite, we may take the limit termwise:
\[
\begin{aligned}
\lim_{\tau\to0^+}\mathrm{DTC}_\tau
&=
\frac{1}{|\mathcal P|}
\sum_{(t,t')\in\mathcal P}
\left(
\mathbb{I}[x_{t,t'}>0]
+
\frac12\mathbb{I}[x_{t,t'}=0]
\right)\\
&=
\mathrm{HTCR}
+
\frac12
\Pr_{(t,t')\in\mathcal P}[x_{t,t'}=0].
\end{aligned}
\]
Because
\[
\mathrm{STCR}
=
\mathrm{HTCR}
+
\Pr_{(t,t')\in\mathcal P}[x_{t,t'}=0],
\]
we obtain
\[
\lim_{\tau\to0^+}\mathrm{DTC}_\tau
=
\frac12
\left(
\mathrm{HTCR}+\mathrm{STCR}
\right).
\]

If there are no tied pairs, then
\[
\Pr[x_{t,t'}=0]=0,
\]
so $\mathrm{HTCR}=\mathrm{STCR}$ and therefore
\[
\lim_{\tau\to0^+}\mathrm{DTC}_\tau
=
\mathrm{HTCR}
=
\mathrm{STCR}.
\]
 
\subsection{From Joint Training to Post-hoc Preservation}
\label{sec:posthoc}

The results above establish $\mathrm{DTC}_\tau$ as a differentiable surrogate
for transition consistency: it converges to the discrete TCR metrics as
$\tau\rightarrow0^+$, while Theorem~\ref{thm:sandwich} shows that increasing
$\mathrm{DTC}_\tau$ raises a certified lower bound on STCR. We therefore define
\[
\mathcal L_{\mathrm{prop}}(\theta)
=
1-\mathrm{DTC}_\tau(\theta).
\]
A standard training-time approach jointly optimizes this property with the
next-response objective,
\[
\min_\theta\;
\mathcal L_{\mathrm{BCE}}(\theta)
+
\lambda\mathcal L_{\mathrm{prop}}(\theta).
\]

In the post-hoc setting, however, continued BCE optimization can further fit the
post-hoc sample rather than preserve the predictive behavior of an already-trained
model. Let $p$ denote the base prediction, $q$ the adapted prediction, and
$y\in\{0,1\}$ the observed response. The change in BCE after adaptation is
\[
\begin{aligned}
\Delta\mathrm{BCE}
&=
\mathrm{BCE}(y,q)-\mathrm{BCE}(y,p)\\
&=
y\log\frac{p}{q}
+
(1-y)\log\frac{1-p}{1-q}.
\end{aligned}
\]
Meanwhile,
\[
KL(p\|q)
=
p\log\frac{p}{q}
+
(1-p)\log\frac{1-p}{1-q}.
\]
Subtracting gives
\[
\begin{aligned}
\Delta\mathrm{BCE}-KL(p\|q)
&=
(y-p)
\left[
\log\frac{p}{q}
-
\log\frac{1-p}{1-q}
\right]\\
&=
-(y-p)(z_q-z_p),
\end{aligned}
\]
where $z_p=\operatorname{logit}(p)$ and
$z_q=\operatorname{logit}(q)$. Hence
\[
\Delta\mathrm{BCE}
=
KL(p\|q)
+
(p-y)(z_q-z_p).
\]

The KL term directly penalizes deviation from the base predictive distribution,
whereas the residual term continues to move the adapted prediction according to
the observed response. Indeed,
\[
\frac{\partial\,\mathrm{BCE}(y,q)}{\partial z_q}
=
q-y,
\]
so at the base prediction $q=p$,
\[
\left.
\frac{\partial\,\mathrm{BCE}(y,q)}{\partial z_q}
\right|_{q=p}
=
p-y.
\]

Now let $\pi(x)=\mathbb E[y\mid x]$ denote the true conditional response
probability. Taking expectation over $y\mid x$ gives
\[
\mathbb E_{y\mid x}[\Delta\mathrm{BCE}]
=
KL(p\|q)
+
(p-\pi)(z_q-z_p),
\]
since $\mathbb E[y\mid x]=\pi$. Consequently,
\[
\mathbb E_{x,y}[\Delta\mathrm{BCE}]
=
\mathbb E_x[KL(p\|q)]
+
\mathbb E_x[(p-\pi)(z_q-z_p)].
\]
The expected first-order BCE pressure at the base model is
\[
\mathbb E_{y\mid x}
\left[
\left.
\frac{\partial\,\mathrm{BCE}(y,q)}
{\partial z_q}
\right|_{q=p}
\right]
=
p-\pi.
\]

Thus, BCE combines prediction-space preservation with continued fitting of the
response residuals, whereas KL isolates the preservation component. This
motivates our post-hoc objective
\[
\mathcal{L}_{\mathrm{post}}(\theta)
=
\lambda\,\mathcal{L}_{\mathrm{prop}}(\theta)
+
\beta\,
\mathbb{E}_x
\left[
\mathrm{KL}\!\left(
p_{\theta_0}(x)\,\Vert\,p_\theta(x)
\right)
\right].
\]

\section{Experimental Setup}

\subsection{Datasets}
    We evaluate on three public benchmarks: XES3G5M \cite{3666122.3667551} (7,652 questions, 865 KCs), ASSISTments2009 \cite{feng2009assistments,assistments2009skillbuilder} (17,737 questions, 123 KCs), and NIPS34 \cite{wang2020diagnostic} (948 questions, 57 KCs). We follow pyKT preprocessing and use its five-fold \texttt{train\_valid} split, with folds 0-3 for training both base models and post-hoc variants and fold 4 for evaluation. This yields 26,712/6,685 train/evaluation windows for XES3G5M, 5,950/747 for ASSISTments2009, and 6,018/1,528 for NIPS34. We use non-overlapping 200-step windows for both training and evaluation to avoid double-counting same-KC transition pairs under sliding-window evaluation.

\subsection{Models}
The following models are used as baselines:
\begin{enumerate}
    \item \textbf{DKT} \cite{piech2015deepknowledgetracing} is a recurrent network that sequentially predicts student performance.

    \item \textbf{DKVMN} \cite{zhang2017dynamickeyvaluememorynetworks} is a recurrent network that utilizes an attention-inspired memory mechanism where KC are stored in a static key matrix and student mastery is stored in a dynamic value matrix.

    \item
    \textbf{Deep-IRT} \cite{yeung2019deepirtmakedeeplearning} utilizes item-response theory (IRT) to re-interpret the DKVMN output.

    \item
\textbf{AKT} \cite{ghosh2020contextawareattentiveknowledgetracing} uses a monotonic attention mechanism to model forgetting by down-weighting practices in the past and performs an IRT theory inspired embedding.

     \item
\textbf{simpleKT} \cite{liu2023simplektsimpletoughtobeatbaseline} uses a simple KC and student interaction representation and the ordinary dot-product attention.

\item
\textbf{sparseKT} \cite{huang2024robustknowledgetracingmodels} encourages sparsity by omitting the contribution of history interactions with small attention scores.

\item
\textbf{QIKT} \cite{chen2023improvinginterpretabilitydeepsequential} utilizes an IRT-based prediction and question-sensitive module to achieve accurate modeling and interpretable output.

\item 
\textbf{UKT} \cite{cheng2025uncertaintyawareknowledgetracing} models student knowledge states as stochastic distributions, and uses Wasserstein self-attention to track distributional state transitions.

\end{enumerate}

\noindent We select models to cover the main KT architecture families: deep sequential models (DKT, QIKT), memory-based models (DKVMN, Deep-IRT), and attention-based models (AKT, simpleKT, sparseKT, UKT). These models are used to evaluate the generalizability of our post-hoc method across architectures.

\subsection{Mastery Estimate}
Following the original TCR paper's use of output-layer scores as KC mastery estimates, we extract scalar mastery scores $p_t \in (0,1)$ without modifying the model architectures. In our implementation, we use predicted correctness probabilities as mastery proxies when explicit scalar mastery scores are unavailable. For QIKT, we use its sigmoid-transformed KC mastery scores; for Deep-IRT, we map its ability scores $a_t$ to $p_t = \sigma(a_t)$, preserving their ordering. The same scores are used for both TCR evaluation and DTC optimization.

\subsection{Base-model training.}
We follow pyKT for standardized preprocessing and model setup \cite{liu2023pyktpythonlibrarybenchmark}, using each architecture's reference implementation; UKT is taken from the authors' official repository \cite{cheng2025uncertaintyawareknowledgetracing}. Base models are trained with Adam using next-response BCE as the main objective, batch size 256, early stopping, and model-specific learning rates when needed for convergence. We additionally verified that continued BCE training from the selected checkpoints produced negligible further AUC improvement. Auxiliary objectives from the original models are retained. We train three paired base/post-hoc runs for each setting. 

\subsection{Post-hoc Adaptation Method} 
We choose QIKT as a representative base model for the main experiments to compare the effect of our post-hoc adaptation with other methods. The exact list of comparisons is defined below:
\begin{enumerate}

    \item \textbf{No anchor} directly optimizes DTC without any preservation term.

    \item \textbf{KL} is our proposed post-hoc method, using
    $\mathrm{KL}\!\bigl(p_{\theta_0}(x)\,\Vert\,\allowbreak
    p_{\theta}(x)\bigr)$
    as the prediction-space anchor, controlled by $\beta$.

    \item \textbf{Reverse-KL} reverses the anchor direction to\\
    $KL\!\left(p_{\theta}(x)\,\Vert\,p_{\theta_0}(x)\right)$,
    also controlled by $\beta$.

    \item \textbf{BCE} jointly optimizes DTC and the original next-response BCE,
    controlled by $\beta$.

    \item \textbf{$L^2$-SP} \cite{li2018explicitinductivebiastransfer} penalizes the squared weight-space deviation
    $\lVert\theta-\theta_0\rVert_2^2$ from the base model.

    \item \textbf{Logit-MSE} \cite{ba2014deepnetsreallyneed} preserves the base predictions by penalizing the
    squared difference between the adapted and base-model logits.

    \item \textbf{LoRA} \cite{biderman2024loralearnsforgets,hu2021loralowrankadaptationlarge} optimizes DTC while restricting adaptation to low-rank
    parameter updates, with low ranks.

    \item \textbf{WiSE-FT} \cite{wortsman2022robustfinetuningzeroshotmodels} performs no additional training, but interpolates
    between the base and DTC-finetuned model weights using coefficient $\alpha$.
\end{enumerate}
We compare representative methods from each adaptation family above. BCE serves as the canonical joint-training baseline from the problem formulation. Function-space baselines include forward KL (ours), reverse KL, and logit-MSE; weight-space baselines include $L^2$-SP and WiSE-FT; restricted-adaptation baselines include LoRA. We additionally include a no-anchor control. Across trainable methods, DTC is held fixed and only the preservation mechanism or trainable scope is varied.

\subsection{Numerical sweep}
For KL, reverse KL, and BCE, we vary the coefficient $\beta$ over\\
$\{64,32,16,4,2\}$. For KL and reverse KL, $\beta$ controls the strength of the prediction-space anchor to the base model, whereas for BCE it controls the strength of the original next-response prediction objective. For Logit-MSE, $\beta$ likewise scales the preservation term penalizing the squared difference
between the base and adapted logits, and is swept over
$\{64,32,16,4,2\}$. For $L^2$-SP, we use the broader grid
$\{64,32,16,4,2,1,0.5,0.25,0.0625,0.03125\}$, as the initial sweep did not cover sufficiently weak weight-space regularization. For WiSE-FT, the interpolation coefficient is selected from $\alpha\in\{0.125,0.25,\ldots,0.875,1.0\}$. Finally, for LoRA, we vary the adaptation rank over $r\in\{1,2,4,8\}$.

\subsection{Use of AI assisted tools.}
Claude Code was used to assist with implementation, code review,
debugging, and refactoring of the experimental pipeline. All AI assisted code was manually verified by the first author before being  used in the reported experiments. The research methodology, experimental design, evaluation criteria, and interpretation of results were determined by the authors.

\section{Results}
We evaluate eight base models across the three datasets and apply our post-hoc
adaptation to improve transition consistency.
\subsection{RQ1: Can DTC Improve Transition Consistency?}

Each model--dataset setting is
repeated with three random seeds. Table~\ref{tab:main} reports the results for
\textbf{RQ1}, which asks whether optimizing DTC consistently improves STCR
across architectures and datasets.

\begin{table*}[!t]

\centering
\caption{Post-hoc DTC optimization with KL anchoring across models and datasets.
Values are mean $\pm$ standard deviation over three paired runs.
Significance is computed by a two-sided paired $t$-test on post--base differences:
$^{*}p<.05$, $^{**}p<.01$, $^{***}p<.001$.}
\label{tab:main}
\begin{tabular}{llcccc}
\toprule
\textbf{Model} & \textbf{Dataset}
& \textbf{Base AUC}
& \textbf{Base STCR}
& \textbf{Post AUC}
& \textbf{Post STCR} \\
\midrule

DKT
& XES3G5M & $0.7833\pm0.0002$ & $0.6095\pm0.0020$
& $0.7834\pm0.0002^{*}$ & $0.6534\pm0.0020^{***}$ \\
& AS2009 & $0.7509\pm0.0011$ & $0.7350\pm0.0085$
& $0.7514\pm0.0011^{**}$ & $0.7733\pm0.0082^{***}$ \\
& NIPS34 & $0.7578\pm0.0001$ & $0.5719\pm0.0017$
& $0.7579\pm0.0001^{*}$ & $0.6249\pm0.0013^{***}$ \\
\hline

DKVMN
& XES3G5M & $0.7800\pm0.0007$ & $0.6198\pm0.0012$
& $0.7800\pm0.0006^{*}$ & $0.6576\pm0.0013^{***}$ \\
& AS2009 & $0.7468\pm0.0009$ & $0.7818\pm0.0047$
& $0.7473\pm0.0009^{*}$ & $0.8106\pm0.0065^{**}$ \\
& NIPS34 & $0.7566\pm0.0003$ & $0.5689\pm0.0034$
& $0.7566\pm0.0003$ & $0.6133\pm0.0043^{***}$ \\
\hline

Deep-IRT
& XES3G5M & $0.7792\pm0.0001$ & $0.6174\pm0.0021$
& $0.7793\pm0.0001^{**}$ & $0.6521\pm0.0022^{***}$ \\
& AS2009 & $0.7431\pm0.0020$ & $0.8034\pm0.0211$
& $0.7435\pm0.0021^{*}$ & $0.8304\pm0.0219^{***}$ \\
& NIPS34 & $0.7564\pm0.0002$ & $0.5804\pm0.0011$
& $0.7564\pm0.0002$ & $0.6248\pm0.0018^{***}$ \\
\hline

AKT
& XES3G5M & $0.8149\pm0.0004$ & $0.5359\pm0.0008$
& $0.8147\pm0.0004^{**}$ & $0.5722\pm0.0002^{***}$ \\
& AS2009 & $0.7631\pm0.0059$ & $0.6196\pm0.0157$
& $0.7656\pm0.0062^{*}$ & $0.6551\pm0.0148^{***}$ \\
& NIPS34 & $0.7864\pm0.0003$ & $0.4795\pm0.0008$
& $0.7863\pm0.0003$ & $0.5032\pm0.0010^{***}$ \\
\hline

simpleKT
& XES3G5M & $0.8148\pm0.0003$ & $0.5348\pm0.0001$
& $0.8148\pm0.0003$ & $0.5694\pm0.0007^{***}$ \\
& AS2009 & $0.7639\pm0.0019$ & $0.5466\pm0.0069$
& $0.7661\pm0.0009$ & $0.5643\pm0.0074^{**}$ \\
& NIPS34 & $0.7884\pm0.0002$ & $0.4777\pm0.0005$
& $0.7885\pm0.0002$ & $0.4962\pm0.0003^{***}$ \\
\hline

sparseKT
& XES3G5M & $0.8090\pm0.0001$ & $0.5439\pm0.0010$
& $0.8088\pm0.0001^{*}$ & $0.5727\pm0.0011^{***}$ \\
& AS2009 & $0.7653\pm0.0013$ & $0.5627\pm0.0055$
& $0.7668\pm0.0011^{*}$ & $0.5752\pm0.0065^{**}$ \\
& NIPS34 & $0.7849\pm0.0001$ & $0.4865\pm0.0011$
& $0.7850\pm0.0000^{*}$ & $0.4995\pm0.0013^{***}$ \\
\hline

QIKT
& XES3G5M & $0.8153\pm0.0002$ & $0.6950\pm0.0014$
& $0.8153\pm0.0002$ & $0.7927\pm0.0022^{***}$ \\
& AS2009 & $0.7706\pm0.0009$ & $0.8232\pm0.0079$
& $0.7707\pm0.0010$ & $0.9168\pm0.0013^{**}$ \\
& NIPS34 & $0.7928\pm0.0001$ & $0.7518\pm0.0032$
& $0.7925\pm0.0001^{*}$ & $0.8610\pm0.0009^{***}$ \\
\hline

UKT
& XES3G5M & $0.8180\pm0.0008$ & $0.5470\pm0.0009$
& $0.8174\pm0.0008^{**}$ & $0.5849\pm0.0015^{***}$ \\
& AS2009 & $0.7778\pm0.0009$ & $0.5809\pm0.0031$
& $0.7778\pm0.0006$ & $0.5977\pm0.0041^{**}$ \\
& NIPS34 & $0.7869\pm0.0002$ & $0.5116\pm0.0022$
& $0.7865\pm0.0003$ & $0.5434\pm0.0036^{***}$ \\

\bottomrule
\end{tabular}
\end{table*}

We report STCR here because, as noted by the authors of the TCR metrics, STCR and HTCR are typically nearly identical in practice, since exact ties in predicted probabilities are rare \cite{bai2026beyond}. Across all 24 model--dataset settings, post-hoc optimization yields a statistically significant improvement in transition consistency at the $\alpha=0.05$ level. This consistent improvement across architectures and datasets provides evidence that optimizing DTC effectively improves the target TCR metric.

Across all 24 model--dataset settings, STCR increases by an average of 0.04, corresponding to a $6.6\%$ relative improvement, and no setting exhibits a decrease in transition consistency. The gains are also observed across all architecture families, suggesting that DTC is not tied to a particular model structure. The results are particularly encouraging for QIKT and Deep-IRT, which explicitly represent student ability separately from response prediction. QIKT achieves the largest average STCR gain (+0.1002), while Deep-IRT improves by +0.0354, with absolute AUC changes below 0.0005 across all six settings. Together, their average STCR gain is +0.0678, approximately 2.2 times the +0.0307 observed for the remaining models. This pattern, especially pronounced in QIKT, suggests that separating mastery estimation from response prediction may provide greater flexibility to improve mastery transitions while preserving predictive performance.

Predictive performance remains an important consideration for model selection, and our post-hoc method largely preserves or slightly improves the base model's predictive accuracy. Across all 24 settings, the mean AUC change is $+0.0003$. 14 settings show a positive AUC change, of which 10 are statistically significant at the $\alpha=0.05$ level, while the remaining 4 positive
changes are not statistically significant. The other 10 settings show small AUC decreases of which 4 are significant. The largest improvement is $+0.0025$, achieved by AKT on AS2009, whereas the largest decrease is only $0.0007$, observed for UKT on XES3G5M. Overall, the substantial gains in transition consistency are obtained with negligible change in predictive performance.

Overall, our experiments empirically demonstrate that the proposed post-hoc adaptation improves transition consistency while largely preserving the predictive performance of the original model. The consistent improvements across all evaluated model--dataset settings suggest that DTC provides a practical objective for adapting the transition behavior of trained KT models. In our formulation, this objective encourages more consistent mastery transitions, while the preservation term penalizes deviations from the base model's predictions. The choice of preservation strategy therefore influences the balance between improving the target behavior and retaining predictive performance. Having established the effectiveness of the adaptation itself, we next ask whether our per-step KL preservation mechanism is preferable to other post-training strategies for constraining model change.
\subsection{RQ2: How Should the Base Model Be Preserved?}

\begin{figure*}[!t]
    \centering
    \includegraphics[width=\textwidth, alt = {Three side-by-side scatter plots for QIKT on XES3G5M, ASSIST2009, and NIPS34. The horizontal axis shows post-hoc STCR and the vertical axis shows AUC. Different markers represent adaptation methods. Black stars mark the
    base model, dotted horizontal lines indicate its AUC, and gray lines trace the Pareto frontiers. The frontiers show that STCR can initially increase with little change in AUC, followed by sharper AUC losses at the highest STCR values.}]{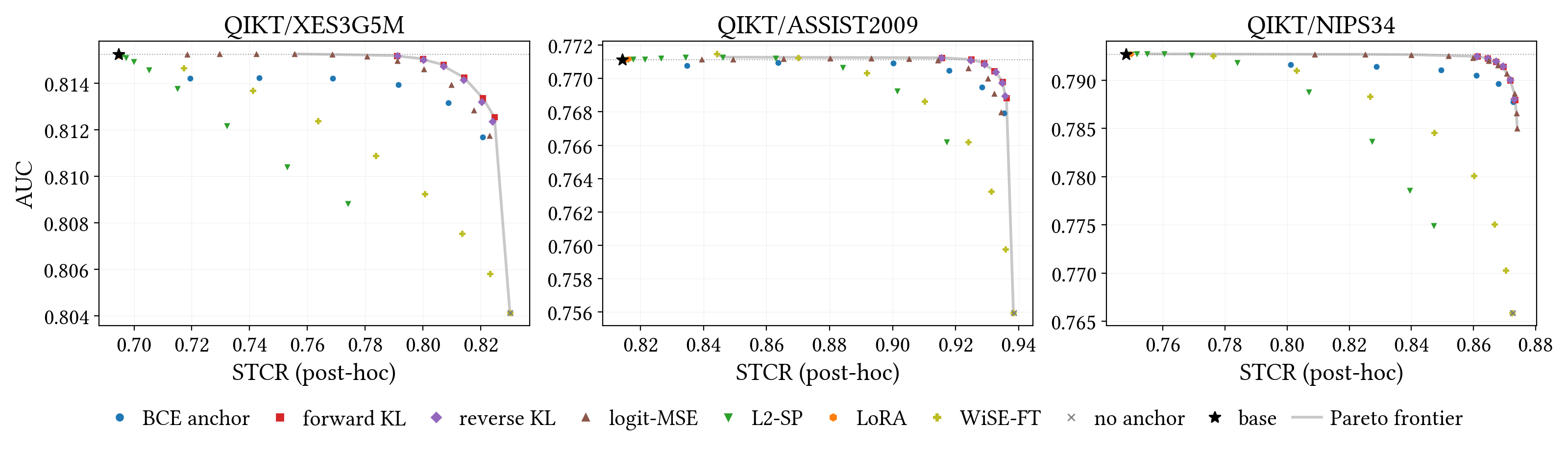}
    \caption{Pareto frontier comparing post-hoc adaptation methods across the three datasets.}
    \Description{Three side-by-side scatter plots for QIKT on XES3G5M, ASSIST2009, and NIPS34. The horizontal axis shows post-hoc STCR and the vertical axis shows AUC. Different markers represent adaptation methods. Black stars mark the
    base model, dotted horizontal lines indicate its AUC, and gray lines trace the Pareto frontiers. The frontiers show that STCR can initially increase with little change in AUC, followed by sharper AUC losses at the highest STCR values.}
    \label{fig:pareto}
    
\end{figure*}

Having established that DTC can improve transition consistency, we next examine how the original model should be preserved during post-hoc adaptation. We compare our per-step KL anchor against representative function-space, weight-space, and
restricted-adaptation baselines, evaluating the trade-off between transition consistency and predictive performance across their hyperparameter sweeps. Figure~\ref{fig:pareto} summarizes these trade-offs through the corresponding Pareto frontiers.

We use QIKT as the base model for this comparison. As shown in Figure~\ref{fig:pareto}, KL dominates the tight end of the trade-off frontier, where substantial gains in STCR are achieved with only small to moderate changes in AUC. Across the 18 KL-anchored configurations, 17 lie on the Pareto frontier. The related reverse-KL variant also performs strongly, with 11 of its 18 configurations lying on the frontier.

Moreover, weaker anchoring can still yield favorable trade-offs. For example, on ASSIST2009 with $\beta=32$, KL anchoring improves STCR by $+0.1108$ while also slightly improving AUC by $+0.00002$. This suggests that relaxing the preservation constraint can permit larger gains in transition consistency without necessarily sacrificing predictive performance.

Let a configuration be dominated if another achieves at least as high AUC and STCR, with a strict improvement in at least one of the two objectives. Under this definition, function-space preservation occupies a large fraction of the
favorable trade-off region. As shown in Table~\ref{tab:pareto_dominance}, among the 93 configurations from the other adaptation families, 77 (83\%) are dominated by at least one function-space configuration, while 85 (91\%) are dominated by some configuration in the full candidate set. The effect is particularly pronounced for BCE anchoring and WiSE-FT, with 18/18 and 21/24 configurations dominated by a function-space point, respectively. $L^2$-SP and LoRA show the same tendency, with 29/36 and 8/12 configurations dominated. While some of these differences may reflect random variation, the aggregate results suggest that function-space preservation,

\begin{table}[!tbp]
\centering
\caption{Pareto dominance of non-function-space adaptation families by
function-space configurations.}
\label{tab:pareto_dominance}
\begin{tabular}{lrrr}
\toprule
\textbf{Family} &
\textbf{\# Config.} &
\textbf{Dom. by Func.} &
\textbf{Dom. by Any} \\
\midrule
BCE anchor & 18 & 18 & 18 \\
$L^2$-SP & 36 & 29 & 33 \\
LoRA & 12 & 8 & 12 \\
WiSE-FT & 24 & 21 & 21 \\
No anchor & 3 & 1 & 1 \\
\hline
\textbf{Total} & \textbf{93} & \textbf{77 (83\%)} & \textbf{85 (91\%)} \\
\bottomrule
\end{tabular}
\end{table}

 particularly the per-step KL
anchor proposed in this work, is a direction for future post-hoc adaptation in knowledge tracing.

\subsection{RQ3: Does Post-hoc Adaptation Preserve Other Validated Properties?}

Having shown that DTC improves transition consistency and that function-space anchoring provides a favorable preservation trade-off, we finally examine whether the adaptation disrupts properties of the base model beyond predictive
performance. Specifically, we evaluate whether the soft equal-opportunity (EO) behavior of the original model is preserved after post-hoc transition-consistency optimization. We measure a soft equal-opportunity gap
\cite{hardt2016equalityopportunitysupervisedlearning,
pleiss2017fairnesscalibration},
defined as the absolute difference in mean predicted correctness
between gender groups, conditioned on correct responses.

\begin{table*}[!t]
\centering
\caption{Soft equal-opportunity preservation under post-hoc DTC adaptation
on NIPS34. Values are mean $\pm$ standard deviation over three paired
runs. $\Delta$STCR and $\Delta$AUC are measured relative to the
EO-adapted checkpoint (+EO).}
\label{tab:eo_preservation}

\begin{tabular}{llcccc}
\toprule
\textbf{Model} & \textbf{Metric} &
\textbf{Base} & \textbf{+EO} &
\textbf{+DTC, KL} & \textbf{+DTC, BCE} \\
\midrule

\textbf{DKT} & EO Gap
& $0.0121\pm0.0005$ & $0.0092\pm0.0015$
& $0.0091\pm0.0014$ & $0.0120\pm0.0003$ \\
& $\Delta$STCR & -- & --
& $+0.0522\pm0.0013$ & $+0.0498\pm0.0028$ \\
& $\Delta$AUC & -- & --
& $+0.00027\pm0.00004$ & $+0.00566\pm0.00065$ \\
\hline

\textbf{DKVMN} & EO Gap
& $0.0109\pm0.0005$ & $0.0081\pm0.0006$
& $0.0081\pm0.0006$ & $0.0110\pm0.0006$ \\
& $\Delta$STCR & -- & --
& $+0.0467\pm0.0008$ & $+0.0537\pm0.0051$ \\
& $\Delta$AUC & -- & --
& $+0.00047\pm0.00007$ & $+0.00294\pm0.00008$ \\
\hline

\textbf{Deep-IRT} & EO Gap
& $0.0101\pm0.0009$ & $0.0073\pm0.0009$
& $0.0074\pm0.0009$ & $0.0103\pm0.0009$ \\
& $\Delta$STCR & -- & --
& $+0.0490\pm0.0014$ & $+0.0525\pm0.0023$ \\
& $\Delta$AUC & -- & --
& $+0.00046\pm0.00002$ & $+0.00306\pm0.00041$ \\
\hline

\textbf{AKT} & EO Gap
& $0.0139\pm0.0004$ & $0.0079\pm0.0007$
& $0.0079\pm0.0007$ & $0.0133\pm0.0005$ \\
& $\Delta$STCR & -- & --
& $+0.0209\pm0.0015$ & $+0.0080\pm0.0073$ \\
& $\Delta$AUC & -- & --
& $+0.00001\pm0.00010$ & $+0.01272\pm0.00510$ \\
\hline

\textbf{simpleKT} & EO Gap
& $0.0118\pm0.0003$ & $0.0058\pm0.0004$
& $0.0058\pm0.0004$ & $0.0119\pm0.0005$ \\
& $\Delta$STCR & -- & --
& $+0.0157\pm0.0005$ & $+0.0174\pm0.0040$ \\
& $\Delta$AUC & -- & --
& $+0.00029\pm0.00003$ & $+0.01171\pm0.00222$ \\
\hline

\textbf{sparseKT} & EO Gap
& $0.0088\pm0.0008$ & $0.0046\pm0.0006$
& $0.0045\pm0.0005$ & $0.0083\pm0.0006$ \\
& $\Delta$STCR & -- & --
& $+0.0125\pm0.0002$ & $+0.0205\pm0.0026$ \\
& $\Delta$AUC & -- & --
& $+0.00033\pm0.00011$ & $+0.01165\pm0.00191$ \\
\hline

\textbf{QIKT} & EO Gap
& $0.0141\pm0.0006$ & $0.0092\pm0.0002$
& $0.0093\pm0.0001$ & $0.0146\pm0.0005$ \\
& $\Delta$STCR & -- & --
& $+0.1204\pm0.0039$ & $+0.0668\pm0.0009$ \\
& $\Delta$AUC & -- & --
& $-0.00014\pm0.00006$ & $+0.00647\pm0.00085$ \\
\hline

\textbf{UKT} & EO Gap
& $0.0115\pm0.0003$ & $0.0065\pm0.0005$
& $0.0064\pm0.0005$ & $0.0131\pm0.0003$ \\
& $\Delta$STCR & -- & --
& $+0.0265\pm0.0023$ & $-0.0129\pm0.0030$ \\
& $\Delta$AUC & -- & --
& $+0.00010\pm0.00010$ & $+0.01039\pm0.00183$ \\

\bottomrule
\end{tabular}
\end{table*}

To answer this question, we run the same 8 models on the NIPS34 dataset with explicit gender label. We first use our post-hoc adaptation method to optimize EO, resulting in the +EO column in Table~\ref{tab:eo_preservation}.  

Then, we run post-hoc DTC adaptation from the EO-adapted checkpoint using either our KL preservation term or the traditional BCE objective. As shown in Table~\ref{tab:eo_preservation}, KL-anchored adaptation preserves the installed fairness property almost exactly across all eight models. The EO gap changes only from $0.0092$ to $0.0093$ for QIKT, from $0.0073$ to $0.0074$ for Deep-IRT, and remains at $0.0058$ for simpleKT, while still improving STCR by $+0.1204$, $+0.0490$, and $+0.0157$, respectively. In contrast, BCE-based adaptation largely removes the fairness improvement, with the EO gaps returning to $0.0146$, $0.0103$, and $0.0119$, values close to or slightly worse than the original base checkpoints. This suggests that anchoring to the deployed model's predictive distribution can preserve a previously installed behavioral property, whereas continued optimization toward the labels can move the model back toward its original prediction optimum and undo that property.

It is worth noting preserving one behavioral property while improving another may depend on whether the model’s predictions can accommodate both objectives. The STCR gains and nearly unchanged EO gaps in Table~\ref{tab:eo_preservation} suggest that such compatibility exists in this setting. More conflicting behavioral objectives may require a trade-off between preservation and adaptation, even with KL anchoring. BCE-based adaptation also achieves larger AUC gains across all eight models, suggesting an empirical trade-off between retaining the EO improvement and obtaining predictive gains.
 
\section{Discussion and Conclusion}

Our results support post-hoc adaptation as a practical way to improve a specified behavioral property of an already-trained KT model. Across eight architectures and three datasets, DTC improves transition consistency while largely preserving AUC. The comparison on QIKT favors prediction-space anchoring within the evaluated settings, and the EO experiment shows that an existing behavioral property can also be retained during subsequent adaptation. The KL term directly encourages preservation of the reference predictions, while DTC specifies the behavior to improve. Our research answer each of our RQs to some extend, while raising further questions for the field to explore next.

\subsection{RQ1: Validity beyond aggregate performance}
RQ1 establishes improvements in the selected transition-consistency metric, while the AUC results describe aggregate predictive performance. AUC evaluates the ranking of responses and can remain stable even when individual predicted probabilities change. Future evaluation should therefore examine the distribution of prediction changes, including large changes affecting particular students, questions, or knowledge components. Measuring calibration and following individual learning trajectories would help determine whether adaptation preserves the predictive behavior relevant to instructional decisions. 

A further question is whether increased STCR corresponds to more faithful estimates of student learning. DTC and STCR operate on the same selected mastery scores, so their agreement primarily supports successful optimization of the intended criterion. When correctness probabilities serve as mastery proxies, changes can reflect both student knowledge and differences in question difficulty. Evaluations using independent mastery assessments and questions matched by knowledge component and difficulty would help establish whether the adapted trajectories better describe learning. Prospective studies could then examine whether these changes improve the instructional decisions supported by KT models.

\subsection{RQ2: Generalization across settings and model sizes}
Our comparison of preservation mechanisms is limited to QIKT and the evaluated hyperparameter grids. Its conclusions should therefore be tested across architectures, model sizes, and data conditions. One relevant factor is anisotropy: equally sized parameter changes can have different effects on predictions. A uniform parameter-distance penalty, such as $L^2$-SP, may consequently restrict changes that improve the behavioral objective while having little effect on response predictions. Prediction-space anchoring may provide greater flexibility in these circumstances. Whether this advantage becomes stronger as models grow remains an empirical question. Future comparisons should vary model size within architecture families, use comparable tuning budgets, and account for differences in parameter count and scale. Including parameter penalties that account for unequal predictive sensitivity would help separate the effect of the chosen distance measure from the broader choice between parameter-space and prediction-space preservation.

\subsection{RQ3: Preservation of interpretable internal states}
RQ3 evaluates preservation through one output-level property, the soft EO gap on NIPS34. Extending this analysis to internal representations would clarify whether adaptation also preserves features used to interpret the model, such as scalar estimates of question difficulty or student ability. Similar response probabilities can arise from different internal decompositions. Compensating changes in ability and difficulty estimates, for example, may leave the response prediction nearly unchanged. Output preservation therefore leaves open whether these quantities retain the relationships that originally made them interpretable.

Future work could track established internal readouts before and after adaptation and examine their agreement with independent measurements. Controlled changes to student histories or question characteristics could further test whether these readouts respond in the expected direction. Such evaluation should distinguish intended corrections to mastery transitions from unintended changes to other interpretable components, allowing the target behavior to improve while retaining previously validated meanings. Preservation may also depend on whether existing and new behavioral objectives admit compatible changes. Studying multiple properties would help identify when these requirements can be satisfied together and when trade-offs become necessary.

\subsection{Future directions}
Taken together, these limitations motivate examining both the representation targeted by DTC and the properties preserved during adaptation. QIKT and Deep-IRT provide useful starting points because our implementation already applies DTC to their explicit mastery or ability scores while anchoring response predictions. Their STCR gains with nearly unchanged AUC motivate a closer examination of how mastery estimates change while predictive performance remains stable. The next step is to test whether the improved trajectories agree more closely with independently measured mastery and whether other components, such as question-difficulty estimates, retain their interpretation.

\begin{acks}

The work described in this paper was fully supported by a grant from the \grantsponsor{RGC}{Research Grants Council of the Hong Kong Special Administrative Region, China}{https://www.ugc.edu.hk/eng/rgc/funding_opport/ecs/index.html} (Project No. HKU~\grantnum{RGC}{27608026}).

\end{acks}

\section*{Ethical Considerations}

Knowledge tracing models may influence educational decisions that affect
students. Improving transition consistency does not by itself guarantee that
model predictions are fair, calibrated, or pedagogically appropriate. Our
fairness-preservation experiment illustrates one such consideration, but it is
limited to the available demographic attribute and should not be interpreted
as establishing fairness more generally. Post-hoc adaptation should therefore
be accompanied by validation of predictive and behavioral properties relevant
to the intended deployment setting.

\bibliographystyle{ACM-Reference-Format}
\bibliography{sigconf1-base}

\appendix
\end{document}